\documentclass[letterpaper]{article}
\usepackage[preprint]{aaai2027}
\usepackage[hyphens]{url}
\usepackage{graphicx}
\usepackage{natbib}
\usepackage{caption}
\usepackage{amsmath,amssymb}
\usepackage{booktabs}
\title{BeamMamba: Multi-Scale State Space Modeling for Wi-Fi Beamforming Feedback Classification}
\author{Lincan (Kelsey) Li}
\affiliations{
 Department of Computer Science\\
 Florida State University\\
 ll24bb@fsu.edu
}

\begin{document}
\maketitle

\begin{abstract}
Wi-Fi beamforming feedback information (BFI) enables contactless activity recognition using signals already generated by wireless communication. However, convolutional BFI classifiers can require substantial parameter budgets, increasing model storage and training costs for resource-constrained edge applications. Meanwhile, processing observations at a fixed temporal resolution does not explicitly distinguish rapid signal variations from broader activity context. These challenges motivate a compact architecture that combines efficient sequence modeling with explicit temporal diversity. We present BeamMamba, a multi-scale state space model for BFI activity classification. A joint time–frequency encoder captures local relationships across time and ordered subcarriers, then compresses them into compact temporal tokens. Selective state space branches process complementary resolutions of the same observation window, representing detailed variations alongside aggregated temporal patterns. A gated cross-scale fusion mechanism adaptively integrates these representations, while temporal pooling emphasizes informative positions for classification. This design allocates model capacity to the structure of BFI measurements, supporting an architecture suited to edge-oriented sensing. Experiments on BeamSense data demonstrate high recognition accuracy with substantially fewer parameters than the evaluated convolutional and recurrent baselines. Ablation and input-budget studies further support the benefits of joint local encoding, multi-scale modeling, and adaptive fusion, establishing BeamMamba as an effective approach to parameter-efficient Wi-Fi sensing.

\end{abstract}

\section{Introduction}

Human activity changes wireless propagation through reflections, scattering, and evolving multipath components. Wi-Fi sensing learns to associate these changes with physical behavior, enabling contactless monitoring and interaction~\citep{ma2019survey,tan2016wifinger}. Many systems use channel state information (CSI), acquired through chipset-specific measurement tools~\citep{halperin2011tool,gringoli2019free}. Beamforming feedback information (BFI) provides another sensing primitive: stations already report compressed channel information to support wireless beamforming. BeamSense and BeamGes show that this feedback also carries useful activity and gesture information~\citep{haque2025beamsense,tang2026beamges}. The modeling opportunity is to extract that information accurately within a small classifier.

The structure of BFI suggests how to allocate this classifier's capacity. Each window contains time points, ordered feedback subcarriers, and angle channels. Neighboring subcarriers describe nearby channel measurements, whereas temporal neighborhoods describe the evolution of activity. Local encoding can combine these relationships before compressing the input. Temporal modeling can then focus on the resulting low-dimensional sequence, using several resolutions to retain detailed changes together with aggregated context. This separation makes the input's structure, rather than a large hidden dimension, the organizing principle of the model.

\textbf{BeamMamba} implements this principle with a narrow convolutional front end and three independent selective state space branches. The front end aggregates local time--subcarrier patterns into ordered bands and projects them to 16-dimensional tokens. The branches process 80, 40, and 20 temporal positions, each spanning the same four-second window. Coarse-to-fine gates control the contribution of aggregated context, and adaptive temporal pooling produces an activity vector. By combining structured BFI compression with Mamba's input-dependent state updates~\citep{gu2023mamba}, the model distributes a small parameter budget over complementary views of the signal.

Across three training seeds, BeamMamba reaches 97.99\% accuracy and 98.27\% Macro-F1 with 10,319 parameters. The adapted BeamSense CNN reaches 97.74\% and 98.16\% with 1,940,875 parameters. BeamMamba thus retains just 0.53\% of the CNN's parameters and leads the comparison in mean classification scores. Class-wise analysis, controlled module changes, and input-budget experiments explain how this compact design behaves, connecting the aggregate scores to its representation and computation.

Our contributions are threefold:
\begin{itemize}
 \item We develop a BFI-oriented representation and local encoder that preserve temporal neighborhoods and ordered subcarrier bands while producing compact temporal tokens.
 \item We construct a multi-scale state space classifier with independent temporal branches, gated cross-scale fusion, and adaptive temporal aggregation, yielding an eleven-class model with 10,319 parameters.
 \item We evaluate the complete design against three baselines and three ablations across three training seeds, and characterize classification quality, class-wise errors, training behavior, and subcarrier-budget effects using measured results.
\end{itemize}

\begin{figure}[t]
 \centering
 \includegraphics[width=\columnwidth]{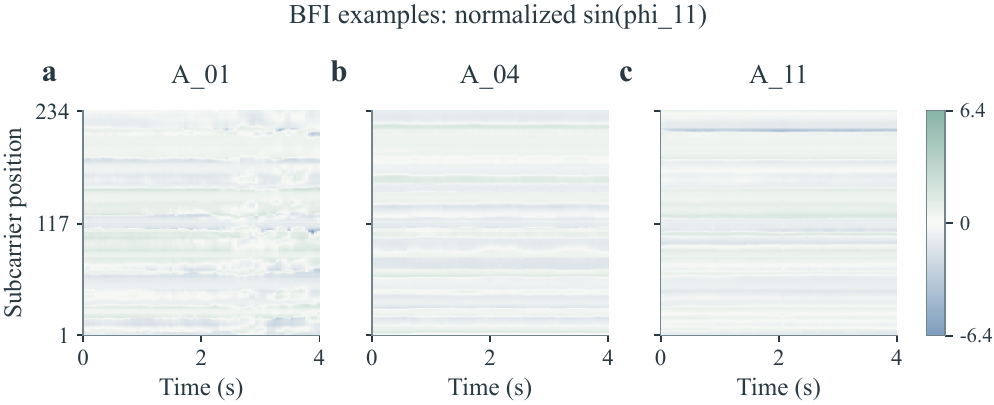}
 \caption{BFI input examples from the first training window of A\_01, A\_04, and A\_11. Each panel displays the normalized sin\_phi\_11 channel with a shared color scale, 80 time points, and 234 ordered feedback subcarriers.}
 \label{fig:input}
\end{figure}

\section{Related Work}

\subsection{BFI-Based Wi-Fi Sensing}

CSI-based systems recognize fine-grained finger gestures and sign language, while domain-aware representations support recognition across sensing conditions~\citep{tan2016wifinger,ma2018signfi,zheng2019widar}. BFI extends this sensing opportunity to feedback generated for beamforming. BeamSense combines feedback angles from multiple stations with convolutional classification and few-shot adaptation~\citep{haque2025beamsense}. BeamGes uses mode adjustment, motion-aware feature extraction, and transfer learning for smartphone gesture recognition~\citep{tang2026beamges}. BeamMamba focuses on the classifier's accuracy--parameter tradeoff for a single feedback link. Its local encoder and temporal pyramid organize computation around the ordered BFI tensor.

\subsection{State Space Models for Time Series Classification}

Time series classifiers learn convolutional or recurrent representations, or classify features obtained through signal transformations~\citep{fawaz2019review}. Fully convolutional networks learn temporal features end to end, InceptionTime combines convolutional scales, and ROCKET applies random convolutional kernels~\citep{wang2017endtoend,fawaz2020inception,dempster2020rocket}. LSTM and bidirectional recurrence encode sequence dependencies through gated recurrent states~\citep{hochreiter1997lstm,schuster1997bidirectional}. Structured state spaces provide efficient sequence representations~\citep{gu2022s4}, and Mamba introduces input-dependent selective dynamics~\citep{gu2023mamba}. BeamMamba uses these dynamics on compressed BFI tokens, with independent branches operating at multiple temporal resolutions and learned gates combining their outputs.

\section{Background and Problem Formulation}

\subsection{Beamforming Feedback Representation}

Explicit beamforming allows a station to report compressed channel information to an access point using quantized feedback angles~\citep{haque2025beamsense}. From one station-to-AP link, we extract periodic angles $\phi_{11},\phi_{21}$ and bounded angles $\psi_{21},\psi_{31}$ at each feedback subcarrier. Sine and cosine encode each $\phi$, preserving periodicity across the angle boundary. The mapping $4\psi/\pi-1$ scales each $\psi$ to a bounded real interval. Four original angles therefore yield six encoded channels. Figure~\ref{fig:input} shows their temporal and ordered-subcarrier organization through one channel after training-derived standardization.

\subsection{Single-Link Activity Classification}

An observation is a tensor $X\in\mathbb{R}^{T\times S\times C}$, where $T$ indexes time, $S$ indexes retained feedback subcarriers, and $C=6$ indexes encoded channels. The main configuration uses $T=80$ and $S=234$, corresponding to four seconds at 20\,Hz. Given a labeled training set, the model learns
\begin{equation}
 p_\theta(y\mid X)=\operatorname{softmax}(f_\theta(X)),
 \label{eq:task}
\end{equation}
where $y\in\{1,\ldots,11\}$ denotes an activity class. Classification operates on fixed windows carrying recording-level activity labels. We use the dataset's verified activity identifiers throughout, keeping the input definition, model outputs, and class-wise evaluation aligned.

\begin{figure*}[t]
 \centering
 \includegraphics[width=\textwidth]{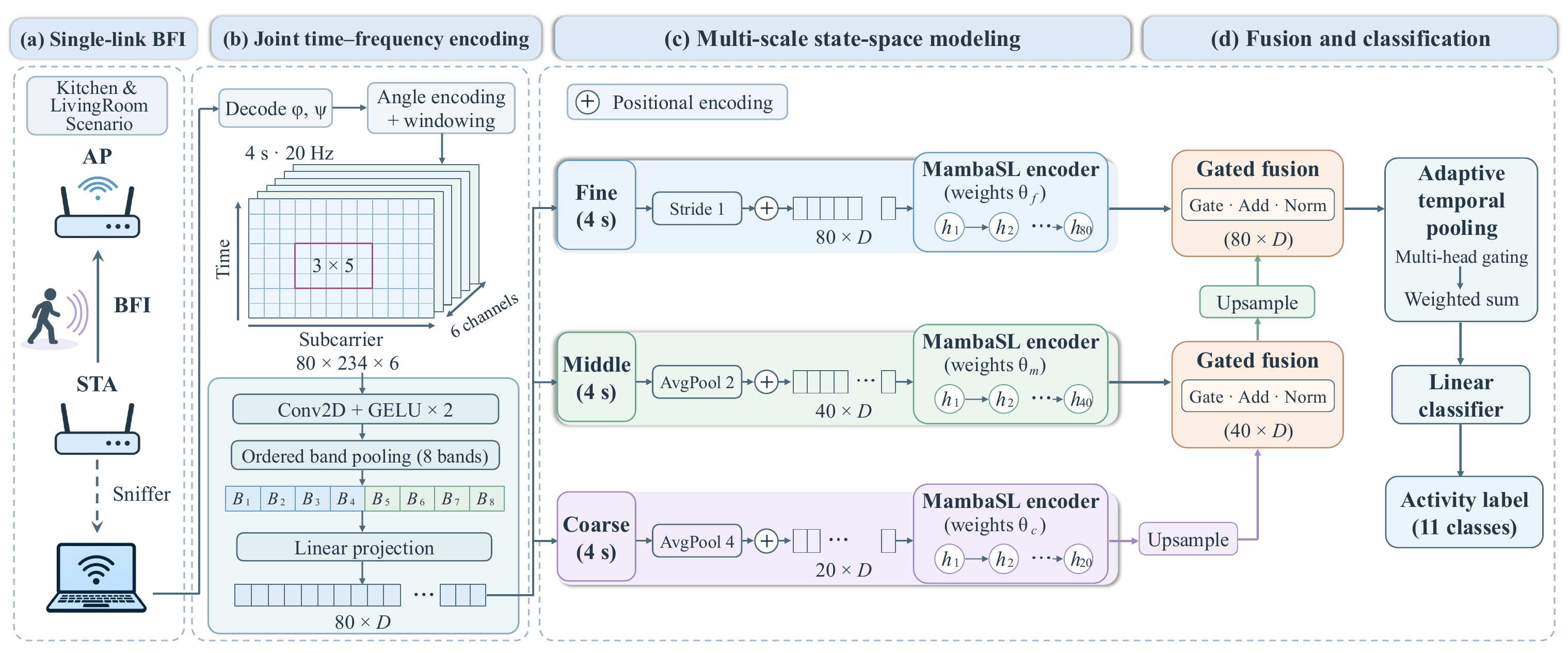}
 \caption{Overview of BeamMamba. A single-link BFI window is encoded by two local convolutions and ordered band pooling. Three independently parameterized state space encoders process 80, 40, and 20 tokens spanning the same four-second window. Coarse representations are interpolated and fused into finer representations through learned gates. Adaptive temporal pooling and a linear classifier yield the activity prediction.}
 \label{fig:framework}
\end{figure*}

\section{BeamMamba}

\subsection{System Overview}

Figure~\ref{fig:framework} shows how BeamMamba operate from a standardized BFI window to its 11-class prediction. BeamMamba's BFI-specific architecture combines joint time-frequency encoding, a temporal pyramid, and gated cross-scale fusion. Compact tokens are processed by three state space branches at complementary temporal resolutions, fused from coarse to fine, and pooled into an activity vector. The MambaSL Encoder consists of state space blocks and gated temporal pooling. The project repository is available online.\footnote{BeamMamba: \url{https://github.com/LincanLi-X/BeamMamba}}.

\subsection{Joint Time--Frequency Encoding}

The front end treats the six encoded features as channels. Two two-dimensional convolutions use $3\times5$ kernels, with the first axis following time and the second following ordered feedback subcarriers. Both layers have four output channels and a GELU activation. Their joint support combines neighboring measurements across time and subcarriers before any dimensionality reduction. This local operation gives temporal modeling a structured input: tokens summarize learned neighborhoods rather than an immediate projection of the flattened 1,404-dimensional feature vector.

The convolutional output is adaptively averaged into eight ordered bands along the subcarrier axis, preserving the full temporal axis. Each time point then has $4\times8=32$ features. A linear projection and layer normalization~\citep{ba2016layer} produce $D=16$ dimensional tokens:
\begin{equation}
 Z=\operatorname{LN}\!\left(W_p\operatorname{vec}_{b}
 \bigl(\operatorname{Pool}_{b}(\operatorname{Stem}(X))\bigr)+b_p\right).
 \label{eq:stem}
\end{equation}
Here, $\operatorname{vec}_{b}$ flattens band and convolution-channel dimensions at each time point. Retaining band order lets the projection combine frequency regions explicitly, while compact tokens keep the subsequent branches small.

\subsection{Selective State Space Encoder}

At each temporal scale, a selective state space encoder named MambaSL captures the evolution of compressed BFI tokens. A linear projection transforms each 16-dimensional token into separate 32-dimensional content and gating streams. The content stream passes through a causal depthwise convolution of width four and a SiLU activation to capture local temporal changes. A selective scan then maintains an eight-dimensional state per channel, using input-dependent step sizes and input/output mappings to adapt memory updates and readout to the observed signal. The resulting features are multiplied by the SiLU-activated gating stream and projected back to 16 dimensions, followed by layer normalization and SiLU. The direct input-to-output feedthrough term is disabled, so the output is formed through the state dynamics. Together, local convolution and selective recurrence combine short-term BFI variations with accumulated temporal context. The shallow structure and narrow feature dimensions of MambaSLMkeep the parameter size small, while preserving sequence length for subsequent cross-scale fusion.

\subsection{Multi-Scale State Space Modeling}

We construct a temporal pyramid using pooling factors $r\in\{1,2,4\}$. Average pooling produces token lengths $T_r=80,40,20$, respectively. Positional encodings locate coarse tokens at the centers of their corresponding original-time groups. Each branch therefore represents the same observation interval at a distinct temporal resolution:
\begin{equation}
 Z^{(r)}=\operatorname{AvgPool}_{r}(Z)+P^{(r)},\qquad
 H^{(r)}=E_r(Z^{(r)}).
 \label{eq:pyramid}
\end{equation}
The fine branch retains detailed evolution, while the other branches aggregate progressively broader temporal neighborhoods. Independent branch parameters allow each encoder to specialize to its resolution, and fusion subsequently combines these representations.

Each $E_r$ contains one selective state space block, followed by layer normalization and SiLU. Its internal state update has the form
\begin{equation}
 s_t=\overline A_t s_{t-1}+\overline B_t u_t,\qquad
 v_t=C_t s_t,
 \label{eq:ssm}
\end{equation}
where $u_t$ is a projected local feature, and $\overline A_t$, $\overline B_t$, and $C_t$ are the step-dependent transition, input, and output maps~\citep{gu2023mamba}. The block includes projection, a width-four local one-dimensional convolution, selective state scanning, and output gating. Token dimension is 16, state size is 8, and expansion factor is 2. We disable the direct input-to-output state-space skip term. Each branch therefore learns a small state-based representation of its assigned resolution.

\subsection{Gated Cross-Scale Fusion}

Fusion starts at the coarsest representation and proceeds toward the finest. Let $F^{(4)}=H^{(4)}$. For successive pairs of coarse and fine scales, interpolation aligns the coarse representation with the fine temporal grid. A learned gate then controls its contribution:
\begin{equation}
 \begin{aligned}
 U^{(r)}&=\operatorname{Interp}(F^{(2r)},T_r),\\
 G^{(r)}&=\sigma\!\left(W_r[H^{(r)};U^{(r)}]+b_r\right),\\
 F^{(r)}&=\operatorname{LN}\!\left(H^{(r)}+G^{(r)}\odot U^{(r)}\right),
 \end{aligned}
 \label{eq:fusion}
\end{equation}
for $r=2,1$. The operator $[\cdot;\cdot]$ concatenates feature vectors, and $\odot$ denotes element-wise multiplication.

Each gate depends on both representations and varies across temporal positions and feature dimensions. The additive path retains the fine-scale features while the gate modulates broader context. The $20\rightarrow40\rightarrow80$ sequence produces $F^{(1)}$ at the original temporal resolution. This design also gives a precise ablation: fixing the gates to 0.5 preserves alignment and additive fusion while replacing adaptive coarse-scale contributions with constant ones.

\subsection{Temporal Pooling and Learning Objective}

Four linear gating heads score each final token. We take the maximum head score at each time point and normalize across time:
\begin{equation}
 \begin{aligned}
 e_t&=\max_{h\in\{1,\ldots,4\}}(w_h^\top F_t^{(1)}+b_h),\\
 \alpha_t&=\frac{\exp(e_t)}{\sum_{j=1}^{T}\exp(e_j)},\qquad
 z=\sum_{t=1}^{T}\alpha_t F_t^{(1)}.
 \end{aligned}
 \label{eq:pool}
\end{equation}
The result is one distribution over temporal positions. Alternative head scores allow different feature patterns to contribute, while the maximum selects the strongest score at each position. The weighted sum then forms one activity vector, accommodating both distributed evidence and concentrated temporal contributions.

A linear $16\rightarrow11$ classifier maps $z$ to logits. Training minimizes mean multiclass cross-entropy,
\begin{equation}
 \mathcal L(\theta)=-\frac{1}{N}\sum_{i=1}^{N}
 \log p_\theta(y_i\mid X_i).
 \label{eq:loss}
\end{equation}
The complete network has 10,319 trainable parameters. A four-channel local front end, fixed-width band compression, and shallow state space branches keep the feature dimensions small throughout. Capacity is distributed across local structure and temporal resolution, yielding a compact model whose training and inference are measured in the evaluation.

\section{Evaluation}

\subsection{Dataset and Preprocessing}

For data acquisition and development, we draw on the data collection approach used in BeamSense~\citep{haque2025beamsense} and collect BFI recordings in Livingroom and Kitchen scenarios. All recordings are processed using the same fixed station-to-AP feedback link. Table~\ref{tab:data} summarizes the class composition and data partitions. We decode valid feedback packets into four angles per subcarrier, apply the six-channel encoding, and aggregate measurements into 20\,Hz bins. Internal gaps are interpolated when surrounding real reports are at most 200\,ms apart. Accepted windows contain at least 80\% directly observed time bins.

\begin{table}[t]
 \centering
 \caption{Dataset composition and temporal split. Counts are four-second windows from one feedback link.}
 \label{tab:data}
 \begin{tabular}{lrrrr}
 \toprule
 Class & Recordings & Train & Val. & Test\\
 \midrule
 A\_01 & 2 & 180 & 32 & 34\\
 A\_02 & 1 & 92 & 18 & 17\\
 A\_03 & 1 & 94 & 13 & 20\\
 A\_04 & 1 & 101 & 19 & 20\\
 A\_07 & 1 & 101 & 19 & 20\\
 A\_09 & 1 & 101 & 19 & 20\\
 A\_10 & 1 & 87 & 16 & 16\\
 A\_11 & 2 & 198 & 38 & 40\\
 A\_13 & 1 & 98 & 19 & 20\\
 A\_19 & 2 & 202 & 38 & 38\\
 A\_20 & 1 & 101 & 19 & 20\\
 \midrule
 Total & 14 & 1,355 & 250 & 265\\
 \bottomrule
 \end{tabular}
\end{table}

Each recording is partitioned chronologically into 70/15/15 train/validation/test intervals before windowing, with four-second guards at boundaries. Windows span four seconds with a two-second stride within each partition. Standardization uses training-window statistics. This produces 1,355 training, 250 validation, and 265 test windows for within-recording temporal evaluation; participants and recording environments are shared across partitions. The test partition includes 26 windows previously assessed during the pilot stage. Activity labels are recording-level IDs, with one or two recordings per class. A\_11 and A\_19 occur in both rooms; other classes occur in one room.

\begin{figure*}[t]
 \centering
 \includegraphics[width=0.90\textwidth]{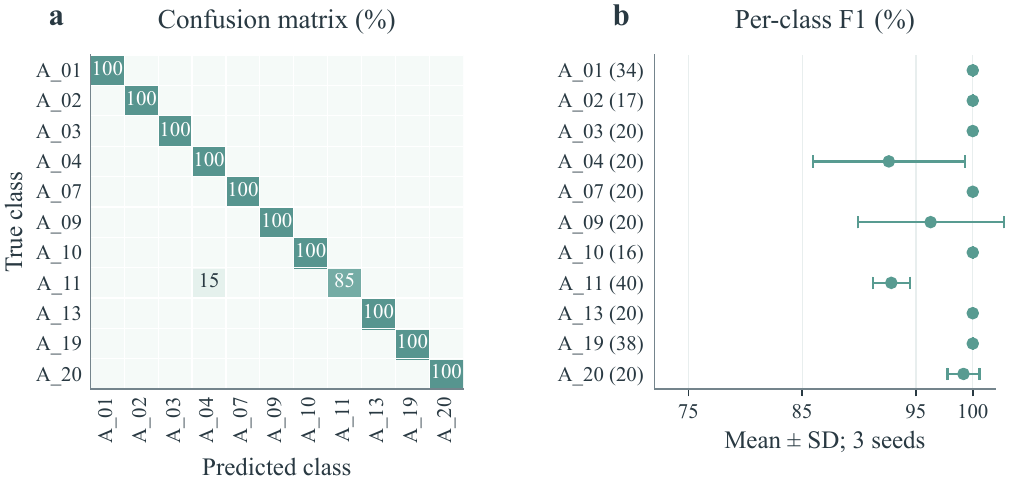}
 \caption{Class-wise results. (a) Row-normalized test confusion matrix for seed 43, epoch 13, selected by validation Macro-F1 and validation loss. The errors are A\_11 predicted as A\_04. (b) Per-class F1, mean $\pm$ sample SD across three training seeds. Parentheses indicate test support. All models use the same 265 test windows.}
 \label{fig:classification}
\end{figure*}

\subsection{Baselines and Evaluation Protocol}

We compare three complementary baselines. A 300-tree random forest~\citep{breiman2001forest} uses temporal means, standard deviations, and mean absolute first differences, giving 4,212 features. BeamSense-CNN adapts the published three-block 128/64/32-channel convolutional topology to our $80\times234\times6$ input~\citep{haque2025beamsense}. CNN-BiLSTM combines a frequency CNN with a two-layer bidirectional LSTM~\citep{hochreiter1997lstm,schuster1997bidirectional} and temporal attention pooling. It is a generic recurrent baseline. All methods use the same partitions, with every neural fit initialized from scratch.

Neural training uses batches of 32, up to 220 epochs, a minimum of 80 epochs, and early stopping after 55 epochs without validation improvement. BeamMamba and its variants use AdamW~\citep{loshchilov2019adamw} with learning rate 0.003 and weight decay 0.001; CNN-BiLSTM uses learning rate 0.001, and BeamSense-CNN uses Adam at 0.0001. Learning rates follow cosine annealing without restarts~\citep{loshchilov2017sgdr}. Baseline fits run on an RTX 6000 Ada; remaining ablation and subcarrier fits run on an RTX PRO 6000 Blackwell Max-Q after a hardware migration.

We use seeds 42, 43, and 44. Checkpoints maximize validation Macro-F1, breaking ties by lower validation cross-entropy. Results report Accuracy and Macro-F1 as mean $\pm$ sample standard deviation across training seeds, evaluated on the same 265 test windows. Balanced Accuracy is retained in the experiment records. Every neural inference benchmark is measured on the same Blackwell device, separating the common timing platform from the training-device allocation.

\begin{figure*}[t]
 \centering
 \includegraphics[width=0.90\textwidth]{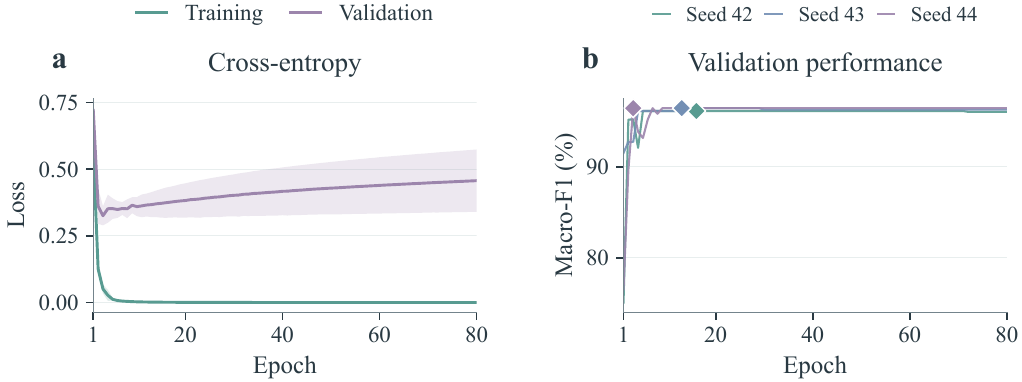}
 \caption{Training dynamics of BeamMamba. (a) Training and validation cross-entropy, mean $\pm$ sample SD across three seeds. (b) Unsmoothed validation Macro-F1. Diamonds identify validation-selected epochs 16, 13, and 3 for seeds 42, 43, and 44, respectively. All three fits run for 80 epochs.}
 \label{fig:training}
\end{figure*}

\subsection{Overall Classification Performance}

BeamMamba leads Table~\ref{tab:baselines} in mean Accuracy and Macro-F1, reaching 97.99\% and 98.27\% with 10,319 parameters. Its advantage over BeamSense-CNN is 0.25 percentage points in accuracy and 0.11 points in Macro-F1, accompanied by a 99.47\% reduction in parameters. The parameter reduction relative to CNN-BiLSTM is 85.39\%. The central result is therefore the joint outcome: the smallest neural network in the comparison also obtains the strongest mean classification scores.

\begin{table}[t]
 \centering
 \caption{Baseline comparison. Scores are mean $\pm$ sample SD over three training seeds. BeamSense-CNN is adapted to our input. RF denotes a 300-tree random forest.}
 \label{tab:baselines}
 \small
 \setlength{\tabcolsep}{3pt}
 \begin{tabular}{lrrr}
 \toprule
 Model & Acc. (\%) & Macro-F1 (\%) & Params (K)\\
 \midrule
 RF & $97.36\pm0.00$ & $97.65\pm0.03$ & ---\\
 BeamSense-CNN & $97.74\pm0.38$ & $98.16\pm0.50$ & 1,940.88\\
 CNN-BiLSTM & $97.48\pm1.21$ & $97.67\pm1.23$ & 70.62\\
 \textbf{BeamMamba} & $\mathbf{97.99\pm0.44}$ & $\mathbf{98.27\pm0.37}$ & \textbf{10.32}\\
 \bottomrule
 \end{tabular}
\end{table}

Temporal summary features already provide 97.36\% accuracy with the random forest. BeamMamba increases both Accuracy and Macro-F1 through a learned representation of the full window tensor. It also exceeds CNN-BiLSTM by 0.60 percentage points in Macro-F1, with a smaller across-seed standard deviation. The comparisons show that structured local encoding and low-dimensional temporal modeling use the available BFI information effectively with a small parameter budget.

\begin{figure*}[t]
 \centering
 \includegraphics[width=0.85\textwidth]{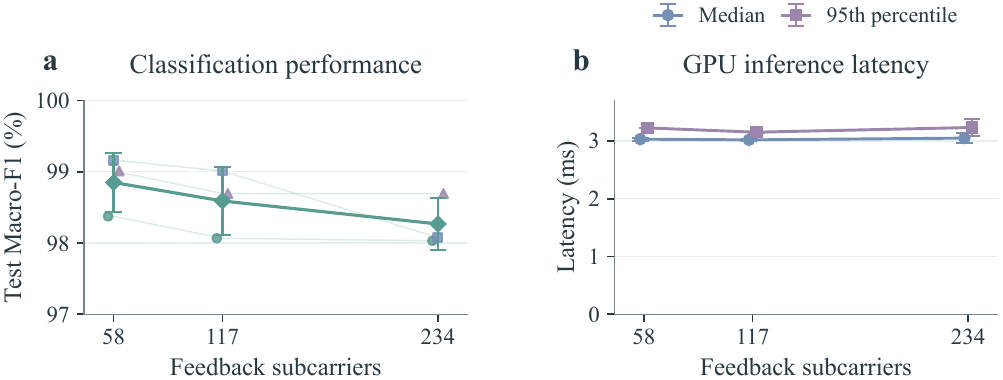}
 \caption{Subcarrier-budget study. (a) Test Macro-F1, mean $\pm$ sample SD across three seeds; smaller markers identify individual seeds. (b) Median and P95 inference latency, each summarized across trained checkpoints. Timing uses one RTX PRO 6000 Blackwell Max-Q, FP32, TF32 off, batch one, GPU-resident inputs, 50 warmups, and 200 repetitions.}
 \label{fig:budget}
\end{figure*}

\subsection{Class-Wise Error Analysis}

Figure~\ref{fig:classification} connects the aggregate scores to individual classes. The validation-selected checkpoint across seeds is seed 43 at epoch 13. It correctly classifies 259 of 265 test windows, with all six errors arising from A\_11 being predicted as A\_04 in a Kitchen recording. Its 97.74\% accuracy is a single-checkpoint score, while Table~\ref{tab:baselines} aggregates three trained models. The per-class panel reports three-seed F1 and test support. Most classes attain consistently high F1; A\_04, A\_09, and A\_11 account for the principal class-wise variation across training seeds.

\subsection{Module Ablation}

Table~\ref{tab:ablation} evaluates three targeted changes to BeamMamba. Single scale retains only the stride-one branch. Fixed fusion replaces learned gates with 0.5 while preserving alignment, additive fusion, and normalization. Frequency-only stem changes both front-end kernels from $3\times5$ to $1\times5$, retaining downstream state space processing. Each variant is trained from scratch using the same split, seeds, and training recipe. The single-scale comparison also measures the reduction in branches and parameters produced by removing the pyramid.

\begin{table}[t]
 \centering
 \caption{Module ablation of BeamMamba. Mean $\pm$ sample SD over three seeds. Fixed fusion uses gate 0.5. The frequency-only stem retains temporal state space blocks.}
 \label{tab:ablation}
 \small
 \setlength{\tabcolsep}{3pt}
 \begin{tabular}{lrrr}
 \toprule
 Variant & Acc. (\%) & Macro-F1 (\%) & Params (K)\\
 \midrule
 \textbf{BeamMamba} & $\mathbf{97.99\pm0.44}$ & $\mathbf{98.27\pm0.37}$ & 10.32\\
 Single scale & $97.36\pm0.38$ & $97.63\pm0.30$ & 4.02\\
 Fixed fusion & $97.11\pm2.08$ & $97.35\pm2.10$ & 9.26\\
 Freq.-only stem & $95.47\pm2.64$ & $95.41\pm3.34$ & 9.92\\
 \bottomrule
 \end{tabular}
\end{table}

The complete model leads every ablation comparison in mean Accuracy and Macro-F1. A single temporal scale reduces Macro-F1 by 0.64 percentage points, and constant fusion reduces it by 0.92 points. Frequency-only front-end kernels produce the largest reduction, 2.85 points. These changes connect performance to the coordinated representation: local temporal encoding supplies useful tokens, multiple resolutions add context, and learned gates adapt their combination. Fixed fusion also has greater seed variation than the complete model, supporting the adaptive design's consistency in this experiment.

\subsection{Training Dynamics}

BeamMamba optimizes rapidly, with validation Macro-F1 stabilizing early in Figure~\ref{fig:training}. Validation selects epochs 16, 13, and 3 for seeds 42, 43, and 44, respectively, while the fixed stopping rule runs each fit for 80 epochs. Training loss approaches zero, and validation cross-entropy increases later, so the selected checkpoints retain the earlier validation optima. On the common Ada platform, mean per-seed training duration is 55.9\,s for BeamMamba, 63.9\,s for CNN-BiLSTM, and 368.3\,s for BeamSense-CNN. These durations include per-epoch evaluation and checkpoint recording.

\subsection{Subcarrier Budget and Inference Cost}

Figure~\ref{fig:budget}(a) evaluates 58, 117, and 234 uniformly selected feedback subcarriers, retaining all six channels and 80 time points. Each condition is retrained from scratch. Macro-F1 is 98.85\%, 98.59\%, and 98.27\%, respectively. The corresponding FP32 inputs occupy 108.75, 219.38, and 438.75\,KiB per window. Retaining 58 subcarriers therefore reduces input storage by 75.21\% while preserving strong recognition. Uniform selection spans the original feedback band, concentrating the representation on fewer samples of the same band.

The corresponding mean median latencies are 3.032, 3.020, and 3.050\,ms in Figure~\ref{fig:budget}(b). Band pooling gives all three conditions the same downstream token dimensions and 10,319 parameters. Reducing subcarriers therefore compresses the input while retaining approximately three-millisecond execution of the complete architecture. Benchmarks use batch one, FP32, TF32 disabled, GPU-resident inputs, 50 warmups, and 200 timed repetitions per checkpoint. Median and P95 are calculated within each checkpoint before aggregation across the three trained checkpoints.

\section{Discussion}

\subsection{Compact Representations for BFI Sensing}

The experiments identify a productive allocation of model capacity. Local time--subcarrier operations encode neighborhoods before compression, while state space branches distribute temporal modeling across resolutions. The complete model's advantage over the single-scale and frequency-only variants supports this combination. Input-budget results extend the same principle to stored or transmitted tensors: 58 retained subcarriers provide high classification quality with approximately one quarter of the input bytes. Together, these results favor preserving measurement organization and compressing the input before temporal modeling.

\subsection{Computation and Deployment Profile}

BeamMamba combines a small parameter footprint with rapid training and millisecond-scale forward execution. On the common Blackwell platform, mean median latency is 3.050\,ms for BeamMamba, 0.889\,ms for BeamSense-CNN, and 0.638\,ms for CNN-BiLSTM. The models thus expose distinct parameter and execution profiles. Each prediction uses a four-second window advanced every two seconds. Observation, preprocessing, and network execution form separate stages, with the reported timings characterizing GPU forward execution.

The compact architecture also reduces the payload of learned weights. Storing each parameter in FP32 gives $4P$ bytes for $P$ parameters: approximately 40.31\,KiB for BeamMamba, 275.86\,KiB for CNN-BiLSTM, and 7.40\,MiB for BeamSense-CNN. These derived weight sizes make the parameter advantage concrete for storing and distributing trained classifiers. The subcarrier budget independently controls the size of each input window. Model distribution and repeated BFI-window storage can therefore be planned around two explicit quantities, with BeamMamba providing a compact weight payload and a configurable signal representation.

\section{Conclusion}

We present BeamMamba, a compact multi-scale state space architecture that addresses two central challenges in BFI-based activity recognition: the large parameter budgets of convolutional classifiers and the need to capture temporal patterns at complementary resolutions. Our approach organizes computation around the structure of BFI measurements. A joint time–frequency encoder captures local dependencies across time and ordered subcarriers, then compresses them into compact temporal tokens. Parallel selective state space branches model detailed signal variations and broader activity context within the same observation window. Gated cross-scale fusion adaptively combines these representations, while temporal pooling emphasizes informative moments for classification. Together, these mechanisms integrate local signal structure with temporal diversity within a small parameter budget. Experiments on the evaluated BeamSense subset show that BeamMamba achieves 97.99\% mean accuracy with 10,319 parameters, leading the compared baselines in mean accuracy and Macro-F1. Ablations support joint local encoding, multiple temporal resolutions, and adaptive fusion, while subcarrier-budget experiments demonstrate strong recognition with reduced input storage. These findings establish structured multi-scale state space modeling as an effective approach to parameter-efficient Wi-Fi sensing. Future work explores cross-domain adaptation and on-device optimization to extend this approach toward broader edge sensing applications.

\clearpage
\bibliography{BeamMamba}
\end{document}